\pdfoutput=1
\documentclass[letterpaper]{article} 
\usepackage{aaai2027}    
\usepackage[hyphens]{url}            
\usepackage{graphicx}                
\usepackage{natbib}                  
\usepackage{caption}                 
\usepackage{booktabs}
\usepackage{amsmath,amssymb}
\usepackage{array}            
\newcolumntype{L}[1]{>{\raggedright\arraybackslash}p{#1}}
\newcommand{\prog}{Progress}
\DeclareMathOperator*{\argmax}{arg\,max}

\title{Understanding Complementarity among Process Reward Models}
\author{
    Xungang Gu\textsuperscript{\rm 1},
    Ming Liu\textsuperscript{\rm 1}\corresponding,
    Gang Li\textsuperscript{\rm 1},
    Hua Wang\textsuperscript{\rm 2},
    He Zhang\textsuperscript{\rm 3},
    Ruohua Xu\textsuperscript{\rm 3}
}
\affiliations{
    \textsuperscript{\rm 1}School of Information Technology, Deakin University, Melbourne, Australia\\
    \textsuperscript{\rm 2}Institute for Sustainable Industries and Liveable Cities, Victoria University, Melbourne, Australia\\
    \textsuperscript{\rm 3}Kexin Technology, Beijing, China\\
    m.liu@deakin.edu.au
}

\begin{document}
\maketitle

\begin{abstract}
Process reward models (PRMs) score intermediate steps of LLM
reasoning, yet different designs are usually studied separately,
leaving their relationships and potential gains from fusion unclear.
We present a unified study of PRM complementarity and fusion: we
organize the design space along four dimensions, instantiate nine
representative PRMs on one frozen policy, and evaluate them on shared
candidate pools for medical multiple-choice reasoning. The PRMs reach
similar selection accuracy but behave differently in how they rank
candidates, where they place their signal, and which aggregator they
favor; they are complementary, erring on substantially
different questions and each recovering many of the others' failures.
To guide the design of complementary PRMs, we relate this error
overlap to differences in supervision and scoring objectives, and find that it follows how the PRMs are constructed. We systematically
compare learned and training-free fusion at the step and trajectory
levels across different PRM combinations. On MedQA, learned step-level
fusion of the Correctness and Progress PRMs performs best, reaching
$0.730$ accuracy, $2.3$ points above the stronger member. With the
MedQA PRMs frozen, adapting only the fuser reaches $0.670$ on
PubMedQA, versus $0.590$ for the stronger member and $0.601$ without
adaptation; on MATH-500, fusing two public math PRMs reaches $0.817$
versus $0.804$ for the stronger one. Code:
\url{https://github.com/DeakinAINLP/PRM}
\end{abstract}

\section{Introduction}
\label{sec:intro}
Process reward models (PRMs) are widely used to make LLM reasoning
reliable: they score the intermediate steps of a solution,
and their scores guide the selection among sampled candidates
\citep{cobbe2021verifiers,uesato2022process,lightman2024lets}. Much
effort has gone into building better PRMs, in very different ways: by simulating completions of a prefix, checking a step
against evidence, reading reward from the model's own probabilities, or
generating a critique (Sec.~\ref{sec:related}).

Because PRMs built so differently judge different aspects of reasoning,
they may select correctly on different questions and thus complement
one another. Combining them could then outperform any single PRM, a
benefit already reported for ensembles of one reward-model design
\citep{coste2024ensembles,eisenstein2023herding} and for specific pairs
of evaluators \citep{wu2025duashepherd,wang2026dprm,zhang2026conffuse}.
Yet PRMs are still developed and evaluated one at a time, each on its
own policy, candidate pool, and protocol, which leaves unclear how the
designs relate and how much can be gained by combining them.

\begin{figure*}[t]\centering
\includegraphics[width=\textwidth]{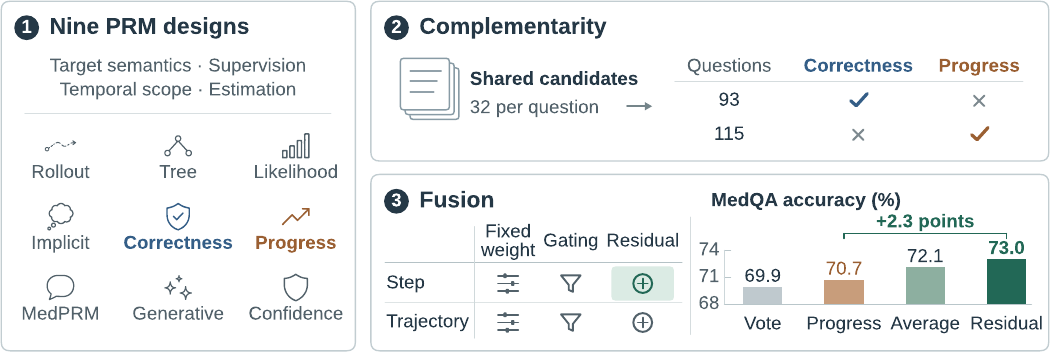}
\caption{Nine PRMs score the same candidates on 1,273 MedQA questions.
For Correctness and Progress, the bars show majority vote, Progress alone,
equal-weight step averaging and the step-level residual fuser selected by cross-validation.}
\label{fig:overview}
\end{figure*}

We close this gap with three connected studies
(Fig.~\ref{fig:overview}), all on one frozen policy with shared
candidate pools, on medical multiple-choice reasoning. \textbf{RQ1
(individual)}: how capable is each differently designed PRM, and what
characterizes its behavior? The first study organizes process reward
along four design dimensions and instantiates nine PRMs. \textbf{RQ2
(relation)}: how complementary are these PRMs, and how does
complementarity relate to their design? The second measures the
agreement and headroom of each pair, and tests how they
depend on design. \textbf{RQ3 (conversion)}: how much of that
complementarity can fusion turn into actual gains? The third compares
training-free and learned fusion at the step and trajectory levels
across PRM combinations, and examines how the gains generalize across
tasks and domains.

Each study yields a finding. Individually, under matched training
budgets, the nine PRMs select with similar accuracy ($0.650$--$0.712$)
yet rank the same candidates differently, place their signal at
different steps, and favor different aggregators. Jointly, all $36$
pairs hold $5.7$ to $10.5$ points of headroom above their stronger
member. This complementarity depends on how the PRMs are constructed: in two design comparisons, fusing two different
designs outperforms fusing two of the same design by $1.6$ points, and
changing only what the teacher sees shifts a PRM's ranking
agreement with the others. Under fusion, available headroom is not
realized gain: the larger source of the gain is questions that both
PRMs get wrong. Learned step-level fusion of the Correctness and
Progress PRMs reaches the highest accuracy, $0.730$ on MedQA, $2.3$ points
above the stronger member ($95\%$ CI $[0.8, 3.9]$); training-free rank
averaging and learned fusion of three PRMs also yield significant gains.
With the PRMs frozen, adapting only the fuser reaches $0.670$ on
PubMedQA against $0.590$ for the stronger member, and fusing two public
math PRMs reaches $0.817$ against $0.804$ on MATH-500. These findings
offer practical guidance: build PRMs with different supervision,
average them first, and select the pair and fusion method on training
questions; for a new task, adapting the fuser alone can already yield
significant gains.

\section{Related Work}
\label{sec:related}
\subsection{Process Reward Models}
Step-level supervision trains stronger verifiers than outcome labels
\citep{uesato2022process,lightman2024lets}, and since human step
labels are expensive, later work automates them. \emph{Simulated-future estimation} scores a prefix by the success
rate of sampled completions, with tree-search variants
\citep{wang2024mathshepherd,luo2024omegaprm,zhang2024restmcts,zhang2025lessons,meds32025};
\emph{evidence-grounded judging} checks each step against retrieved
evidence \citep{medprm2025}; \emph{implicit and intrinsic signals}
read reward from the model itself
\citep{yuan2025implicit,mcnig2026,kadavath2022know}; and
\emph{generative verification} casts it as critique-then-verdict
generation
\citep{zhang2024genrm,khalifa2025thinkprm,zhao2025genprm}. These feed
verifier-guided selection
\citep{cobbe2021verifiers,snell2024scaling,brown2024monkeys}, whose
verifier-free counterpart is answer voting \citep{wang2023sc}, and
step-error benchmarks \citep{zheng2024processbench,prmbench2025};
\citet{prmsurvey2026} survey them.

\subsection{Complementarity and Ensembling of Reward Models}
Diversity among reward models has been engineered by seed and data
\citep{coste2024ensembles,eisenstein2023herding,rame2024warm}, by
prompt and aspect \citep{cua2025rewardbench,mav2025}, and by gating
two directional views of one PRM \citep{biprm2025}, and the dependence
among black-box LLM judges has been audited statistically
\citep{yun2026independent}. Closest to us are systems that pair two
different evaluators: DuaShepherd \citep{wu2025duashepherd} multiplies
stepwise-correctness and potential scores, DPRM \citep{wang2026dprm}
couples knowledge-graph and chain-of-thought implicit PRMs, and
ConfFuse \citep{zhang2026conffuse} fuses global trajectory confidence
with step-level PRM confidence. Each studies one pair of signals; we
compare nine PRMs on shared pools, measure every pair's
headroom, and test how supervision shapes it and which fusion converts
it.

\section{A Framework for PRM Complementarity and Fusion}
\label{sec:framework}
For a question $q$, a frozen policy generates $N$ candidate
trajectories $\mathcal{T}_q=\{\tau_{q1},\dots,\tau_{qN}\}$, and every
PRM in an experiment scores these same candidates. Trajectory
$\tau_{qi}$ has ordered steps $(s_{qi1},\dots,s_{qiT_i})$ and a binary
outcome $y_{qi}\in\{0,1\}$, whether its final answer is correct. PRM
$h$ assigns each step a score $r^{(h)}_{qit}$, and an
aggregator $A_h$ turns step scores into a trajectory score
\begin{equation}
R^{(h)}_{qi}=A_h\!\left(r^{(h)}_{qi1},\dots,r^{(h)}_{qiT_i}\right),
\end{equation}
after which selection returns $\argmax_i R^{(h)}_{qi}$. Aggregation
acts on one PRM's step scores; fusion combines several PRMs' scores for
the same candidate into one, either step by step before aggregation or
once after it.

\subsection{A Design Space and Nine PRMs}
\label{sec:design}
\begin{table*}[t]\centering\small\setlength{\tabcolsep}{3.5pt}
\begin{tabular}{@{}L{0.88in}L{1.22in}L{1.4in}L{0.88in}L{1.2in}L{0.72in}@{}}
\toprule
PRM & Target semantics & Supervision information & Temporal scope & Estimation mechanism & Aggregator \\
\midrule
Confidence (Cf)  & Model Confidence        & self-derived probability  & prefix-only      & entropy / confidence   & token mean \\
Likelihood (Lk)  & Progress                & gold answer               & prefix-only      & likelihood gain        & product \\
Implicit (Im)    & Reachability (relative) & trajectory outcome        & prefix-only      & policy log-ratio       & min \\
Rollout (Ro)     & Future Reachability     & trajectory outcome        & simulated future & Monte-Carlo estimation & min \\
Tree (Tr)        & Future Reachability     & trajectory outcome        & simulated future & search value back-up   & min \\
Correctness (Co) & Local Validity          & gold + evidence + teacher & prefix-only      & discriminative judging & mean w/o last \\
\prog{} (Pr)     & Progress                & teacher (gold-blind)      & full reasoning   & discriminative judging & min \\
Generative (Ge)  & Local Validity          & critique, no evidence     & full reasoning   & critique-then-verdict  & min \\
MedPRM (Mp)      & Local Validity          & gold + evidence + teacher & full reasoning   & discriminative judging & min \\
\bottomrule
\end{tabular}
\caption{Nine PRMs in the design space, with the codes used throughout
and each PRM's fixed aggregator.}
\label{tab:nine}
\end{table*}

Four dimensions organize the process-reward designs we study.

\textbf{Target semantics: what is evaluated.} \emph{Local validity}
asks whether the step is sound given the prefix; \emph{future
reachability}, whether a correct answer can still be reached from this
state; \emph{progress}, whether the reasoning moves toward or away
from a correct answer; \emph{model confidence}, how certain the model
is of its own output. A step can be true and still not advance
the solution, which separates Correctness from Progress below.

\textbf{Supervision information: what the label may use.} The gold
answer (the labeler knows which answer is correct), a trajectory's
outcome (only whether it ended in a correct answer), external evidence,
a teacher model's judgment, or nothing beyond the model's own
probabilities.

\textbf{Temporal scope: how far the labeler sees.}
\emph{Prefix-only}, the question and the steps so far; \emph{simulated
future}, sampled continuations judged by their outcomes; or \emph{full
reasoning}, which adds the steps that actually followed. This concerns
labeling only: no PRM sees later steps, the gold answer or the outcome
when it scores a step.

\textbf{Estimation mechanism: how the score is produced.} Intrinsic
probability statistics, Monte-Carlo value estimation, search with
value back-up, policy-ratio estimation, discriminative judging, and
generative critique-then-verdict.

\paragraph{Nine instantiations.} Table~\ref{tab:nine} places nine
representative PRMs in this space. Three need no teacher
annotation:
\textbf{Confidence} reads statistics of the policy's own next-token
distribution; \textbf{Likelihood} (RAWR, \citealp{mcnig2026}) is
trained to predict, from the prefix alone, the gain in the gold
option's log-likelihood margin over the question alone; \textbf{Implicit} \citep{yuan2025implicit} reads the
log-ratio of an outcome-trained adapter against the frozen policy.
Two estimate reachability from simulated futures: \textbf{Rollout}
\citep{wang2024mathshepherd} labels a step by the fraction of
stochastic completions from its prefix that reach the gold answer,
and \textbf{Tree} \citep{zhang2024restmcts} distills the values backed
up through a gold-grounded search tree. Four are teacher-judged:
\textbf{Correctness} regresses a gold-aware teacher's rating of each
step's local factual correctness, with retrieved evidence in
both the teacher's prompt and the PRM's input; \textbf{\prog{}}
regresses a gold-blind teacher's whole-trajectory grades of each step
as progress, neutral or regression, with no evidence at either stage;
\textbf{Generative} \citep{zhang2024genrm,khalifa2025thinkprm} writes
a critique per step and scores by its verdict token; \textbf{MedPRM}
trains on Med-PRM's released step labels \citep{medprm2025}, which a
judge model assigned from the gold answer, evidence and the whole
solution. All but Confidence train a LoRA adapter \citep{hu2022lora}
on the frozen policy; the six with a scalar scoring layer (Lk, Ro, Tr,
Co, Pr, Mp) share architecture, optimizer and a budget of 16{,}000
labeled steps.

\paragraph{From steps to a selection.} A PRM reaches selection
only through its aggregator, and each aggregator encodes an
assumption: \textbf{minimum} (one fatal step sinks the trajectory),
\textbf{mean} (distributed evidence), \textbf{product} (every step
must hold), and \textbf{last} (terminal state);
Correctness uses the mean without the last step. Each PRM's aggregator
(Table~\ref{tab:nine}) is fixed in all experiments; RQ1 additionally
varies the aggregator alone.

\paragraph{Two design comparisons.} Comparing the nine PRMs shows
whether differently designed PRMs are complementary; two further
comparisons test the role of design itself. The first tests whether
complementarity comes from the difference in design: Correctness and
Progress are each trained twice with different seeds, and pairs of
different designs are compared with pairs of two instances of the same
design. The second tests whether changing one dimension alone changes
how a PRM ranks candidates: with the Progress rubric, the training
samples and the PRM's input fixed, only whether the teacher reads the
steps after the current one is varied.

\subsection{Measuring Complementarity}
\label{sec:measure}
Single PRMs are evaluated by \textbf{Selection Accuracy},
$\mathrm{Acc}(h)=P(\text{PRM }h\text{ picks a correct trajectory})$,
defined on all questions and matching deployment, and by a ranking
diagnostic, \textbf{conditional pairwise ranking} (an AUC): on
questions holding both classes, the probability that a correct
trajectory outranks a wrong one, computed per question and averaged.
The \textbf{candidate-pool oracle}, the fraction of questions whose
pool holds any correct trajectory, is the highest accuracy any
selector can reach.

Between two PRMs, the same-question Spearman correlation of candidate
rankings measures how similarly they rank. Complementarity instead
concerns what they finally select \citep{giacinto2001,kuncheva2003}:
on each question both are correct, only one is, or neither. The
questions where the stronger PRM is wrong and the weaker one is
correct are what choosing between the two can win, and their
share is the pair's \textbf{headroom},
\begin{equation}
H(A,B)=P(\text{only the weaker PRM is correct}).
\end{equation}
A fusion $F$ has \textbf{gain} $\mathrm{Acc}(F)-S$ over the stronger
PRM, whose accuracy is $S=\max[\mathrm{Acc}(A),\mathrm{Acc}(B)]$. The
gain is the sum of what fusion changes on three kinds of question:
where only one PRM is correct, it can gain at most the headroom over
always following the stronger PRM; where both are wrong, it can only
gain, by ranking first a correct candidate that neither PRM selected;
where both are correct, it can only lose.

\subsection{Fusion Mechanisms}
\label{sec:fusion}
A fusion method is fixed by three things: what
the fuser reads, how it combines, and how it is trained and selected.

\textbf{What the fuser reads.} Three choices. The first is the level:
\emph{trajectory-level} fusion combines the trajectory scores that each
PRM obtains with its own aggregator; \emph{step-level} fusion combines
the PRMs' scores at every step and then aggregates the fused step
scores by a soft minimum, a weighted mean that emphasizes low-scoring
steps. The second is the form of the scores: \emph{standardized
scores} (zero mean and unit variance per PRM) keep the distances
between candidates, while \emph{within-question ranks} keep only their
order and are used at the trajectory level. The third is whether the
fuser also reads each PRM's \emph{hidden representation}, the internal
vector from which the PRM computes its score: that of the current step
at the step level, and the average over steps at the trajectory level.

\textbf{How it combines.} Let $(u,v)$ be the two PRMs' scores. We
compare four operators that learn progressively more:
\begin{align}
\text{Fixed weight:}& \quad z=\alpha\,u+(1-\alpha)\,v,\\
\text{Gating:}& \quad z=g\,u+(1-g)\,v,\\
\text{Residual:}& \quad z=\tfrac{1}{2}(u+v)+r.
\end{align}
\emph{Equal weight} sets $\alpha=\tfrac12$ and needs no training.
\emph{Fixed weight} learns one $\alpha$ shared by all inputs.
\emph{Gating} lets the weight $g$ vary with the input, and its output
still lies between the two scores. \emph{Residual} adds a bounded
correction $r$ to the mean of the two scores, so its output can lie
outside them. Both $g$ and $r$ come from a small network that reads the
two PRMs' hidden representations or, in a score-only variant, just the
two scores. Equal weight on trajectory-level standardized scores or
ranks gives the training-free \emph{score averaging} and \emph{rank
averaging}; the three learned operators at the two levels give six learned
configurations. With three PRMs, the mean and the network input extend
to all three.

\textbf{How it is trained and selected.} The PRMs stay frozen and only
the fuser is trained, so it can be refit on a new task without
retraining them. A training example is one
question's candidate set holding both correct and wrong trajectories,
and the loss ranks candidates within the question, supervised only by
final correctness; no step carries a label at fusion time. Fusion
training excludes every trajectory that contributed a training row to
any PRM. The configuration, and the pair when several are available,
are chosen by cross-validation on training questions before the test
set is scored. To separate what a second PRM adds from what the fusion
network adds, we also train a network of the same size that reads a
single PRM.

\section{Experimental Setup}
\label{sec:protocol}
\paragraph{Tasks and candidates.} The main analyses use five-option
MedQA \citep{jin2021medqa}, evaluated on the $1{,}273$ questions of the
official test set. The policy is Llama-3.1-8B-Instruct
\citep{llama3}, frozen throughout; $N{=}32$ trajectories per question
are sampled once and shared by every PRM, and correctness is strict
letter exact-match against the gold option. Transfer uses PubMedQA \citep{jin2019pubmedqa} and the
medical subjects of MMLU \citep{hendrycks2021mmlu} with the same policy
and pool size. The mathematics experiment uses MATH-500
\citep{hendrycks2021math,lightman2024lets}: Qwen2.5-Math-1.5B-Instruct
\citep{yang2024qwen25math} generates $16$ candidates per question, and
we fuse two public PRMs, Qwen2.5-Math-7B-PRM800K
\citep{zheng2024processbench} and Granite-3.3-8B-Math-PRM-v2
\citep{granite2026mathprm}.

\paragraph{PRMs and teachers.} The PRMs train on candidates drawn from
$5{,}000$ MedQA training questions, and MedPRM on Med-PRM's released
solutions and labels; scoring uses only the 8B model. One fixed teacher
(DeepSeek-v4-flash) supplies teacher labels under the per-PRM
conditions of Sec.~\ref{sec:design}, and evidence-fed PRMs receive the
same top-5 passages.

\paragraph{Fusers.} Scores are standardized with the mean and standard
deviation of the fusion-training questions. The gating and residual
network has one hidden layer of width $96$, the residual correction is
bounded to $[-5,5]$, and the soft minimum uses a fixed temperature of
$0.3$. Learned fusion is
reported as the mean of four seeds.

\paragraph{Statistics.} All intervals are $95\%$ paired-bootstrap
intervals over the test questions; those marked as adjusted are
Bonferroni-corrected over a prespecified family of comparisons.
The voting baseline is close to the
self-consistency published for the same policy \citep{medprm2025}.

\section{Results}
\label{sec:results}
Unless stated, numbers are selection accuracy on the MedQA test set,
each PRM with its fixed aggregator (Table~\ref{tab:nine});
single-PRM accuracies carry a bootstrap standard error of about
$\pm0.013$, and differences are computed before rounding.

\begin{figure*}[t]\centering
\includegraphics[width=\textwidth]{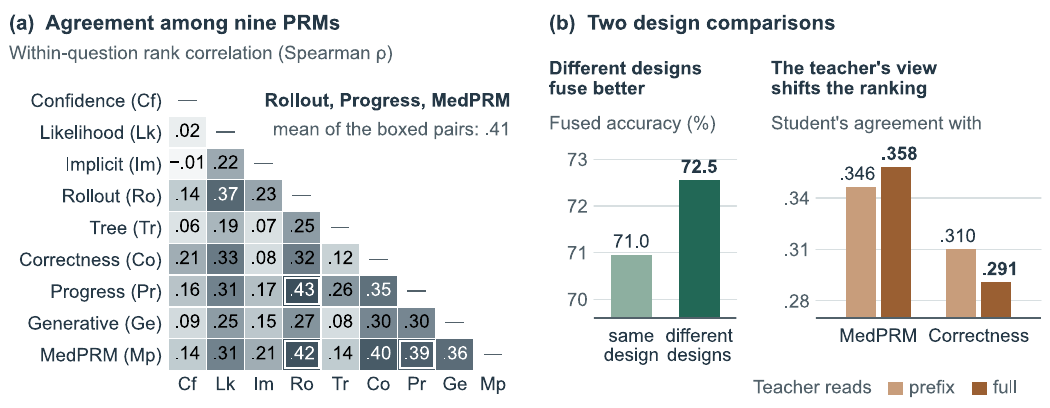}
\caption{(a) Rank correlation of every pair (codes as in
Table~\ref{tab:nine}); boxed: the pairs among the three PRMs that agree most. (b)
Left: mean accuracy of fusing Correctness with \prog{} (four pairs)
or two instances of one design (two pairs). Right:
rank correlation of a \prog{} PRM with MedPRM and with Correctness when
its teacher reads the prefix or the full reasoning.}
\label{fig:rq2}
\end{figure*}

\subsection{RQ1: Individual Capability and Behavior}
\label{sec:results-rq1}

\begin{table}[tb]\centering\small\setlength{\tabcolsep}{8pt}
\begin{tabular}{@{}lcc@{}}
\toprule
PRM & Sel.\ Acc & Cond.\ AUC \\
\midrule
Tree        & .650 & .565 \\
Implicit    & .661 & .656 \\
Confidence  & .668 & .557 \\
Rollout     & .675 & .687 \\
Likelihood  & .677 & .614 \\
Correctness & .690 & .625 \\
Generative  & .697 & .668 \\
\prog{}     & .707 & .676 \\
MedPRM      & .712 & .728 \\
\bottomrule
\end{tabular}
\caption{Selection accuracy and conditional AUC of each PRM (RQ1).
Reference points: majority vote $0.699$; candidate-pool oracle
$0.946$.}
\label{tab:rq1}
\end{table}

\textbf{Accuracy sits in a narrow band.} The nine PRMs all select
within $0.650$--$0.712$ (Table~\ref{tab:rq1}), a band around the
voting baseline ($0.699$). The frozen policy has already sampled a correct trajectory on
$94.6\%$ of the questions (the candidate-pool oracle), yet even the strongest single PRM
fails to select it on $23\%$ of them. The bottleneck is recognizing
the correct candidate, not generating it. The band is not sensitive to
training length: with the $16{,}000$ labeled steps fixed, tripling the
number of updates raises the validation accuracy of Correctness,
\prog{} and MedPRM by only $0.6$ to $1.6$ points.

\textbf{Similar accuracy hides different behavior.} Rollout and
Likelihood select almost equally well ($0.675$ and $0.677$), yet differ
widely in how well they rank correct candidates above wrong ones (AUC
$0.687$ and $0.614$). Changing only the aggregator moves selection
accuracy in directions that depend on the PRM:
reading only the last step raises Generative from $0.697$ to $0.712$
but lowers \prog{} from $0.707$ to $0.692$, so the PRMs place their
useful signal at different steps. Similar accuracy with different
behavior suggests that the PRMs select correctly on different
questions, which RQ2 examines.

\subsection{RQ2: Complementarity}
\label{sec:results-rq2}

\begin{table*}[t]\centering\small
\begin{minipage}[t]{0.56\textwidth}\centering
\setlength{\tabcolsep}{4.5pt}
\begin{tabular}{@{}llccccc@{}}
\toprule
\multicolumn{2}{@{}l}{(a) Learned fusion} & Ro+Co & Co+Pr & Pr+Mp & Co+Mp & Ro+Pr \\
\midrule
\multicolumn{2}{@{}l}{Stronger member} & .687 & .707 & .712 & .712 & .707 \\
\midrule
Step  & Fixed weight & .700 & .722 & .714 & \textbf{.716} & .689 \\
      & Gating       & .697 & .715 & .715 & \textbf{.716} & .676 \\
      & Residual     & \underline{\textbf{.703}} & \underline{\textbf{.730}} & .716 & .708 & .698 \\
Traj. & Fixed weight & .679 & .706 & .712 & .712 & .699 \\
      & Gating       & .677 & .709 & .712 & .712 & .685 \\
      & Residual     & .697 & .714 & \underline{\textbf{.718}} & \underline{.711} & \underline{\textbf{.703}} \\
\midrule
\multicolumn{2}{@{}l}{Headroom (points)} & 8.0 & 7.3 & 6.8 & 6.0 & 5.8 \\
\bottomrule
\end{tabular}
\end{minipage}\hfill
\begin{minipage}[t]{0.42\textwidth}\centering
\setlength{\tabcolsep}{4.5pt}
\begin{tabular}{@{}lcccc@{}}
\toprule
(b) & Stronger & Score & Rank & Learned \\
    & member   & average & average & Residual \\
\midrule
Co+Mp    & .690 & .708$^{\dagger\ast}$ & .719$^{\ast}$ & .692 \\
Co+Pr    & .687 & .712 & .720$^{\ast}$ & .695 \\
Pr+Mp    & .690 & .715 & .709 & .710 \\
Co+Lk    & .687 & .683 & .690 & -- \\
Lk+Mp    & .690 & .703 & .706 & -- \\
Lk+Pr    & .683 & .700 & .685 & -- \\
Co+Pr+Mp & .690 & .727 & .721 & .715$^{\ast}$ \\
\bottomrule
\end{tabular}
\end{minipage}
\caption{Fusion on MedQA (selection accuracy). (a) Learned fusion of
five pairs: four-seed means, members as scored for fusion, fusers
trained on $1{,}117$ questions with $12$ candidates each. Underlined:
selected by cross-validation; bold: highest. (b) Fusion of Correctness, \prog{}, MedPRM and Likelihood PRMs trained
on questions disjoint from the $750$ used to fit and choose fusers
(alone: .687, .683, .690, .638). $\dagger$: chosen on training
questions; $\ast$: above every member after Bonferroni correction.}
\label{tab:trained2x2}
\end{table*}

\textbf{Complementarity is universal and sizeable.} The nine PRMs
rank the same candidates differently: within-question rank
correlations lie between $-0.01$ and $0.43$, with a median of $0.22$
(Fig.~\ref{fig:rq2}a). Different rankings become different selections:
every one of the $36$ pairs holds between $5.7$ and $10.5$ points of
headroom over its stronger member (median $7.3$). For comparison, the
best and the worst of the nine PRMs are only $6.3$ points apart, so
giving a PRM a partner offers more potential than replacing it with
the best one; even among the five most accurate PRMs, every pair holds
$6.3$ to $7.5$ points. Take Correctness and \prog{}: \prog{} alone
selects at $0.707$, and choosing correctly between the two selections
on every question would reach $0.780$. The two ask different questions
of a step, whether it is true and where it takes the solution: in an
audit of $100$ trajectories, $25$ contain a step that is factually
sound yet leads the solution away from the answer.

\textbf{Complementarity is determined by design.} Pairs whose rankings
agree more hold less headroom (Spearman $-0.50$ over the $36$ pairs).
The three PRMs that agree most are Rollout, \prog{} and MedPRM (boxed
in Fig.~\ref{fig:rq2}a; mean correlation $0.41$, against $0.08$ among
the three PRMs that need no teacher), and their pairs all hold less
headroom than the median ($5.7$ to $6.8$ points). Their supervision
comes from three different sources; what they share is labels that use
what follows the current step. Changing only this, from a teacher that
reads the prefix to one that reads the full reasoning, moves the
\prog{} PRM's rankings toward MedPRM and away from
Correctness (the correlation gap widens by $0.031$, adjusted $95\%$ CI $[0.019, 0.043]$;
Fig.~\ref{fig:rq2}b). A PRM of a different design also adds more than a second instance
of the same design: with architecture, training budget and fuser held fixed,
fusing Correctness with \prog{} reaches $0.725$ against $0.710$ for
fusing two instances of one design, a difference of $1.6$ points
($95\%$ CI $[0.7, 2.5]$; Fig.~\ref{fig:rq2}b). This holds across
training runs: the four \prog{} PRMs of the teacher comparison (two
seeds, two teacher views) each fuse with Correctness by rank averaging
to $0.713$--$0.730$, above both members every time. A second PRM
should therefore be built with different supervision rather than by
training the first again.

\subsection{RQ3: Conversion by Fusion}
\label{sec:results-rq3}

\begin{figure}[tb]\centering
\includegraphics[width=\columnwidth]{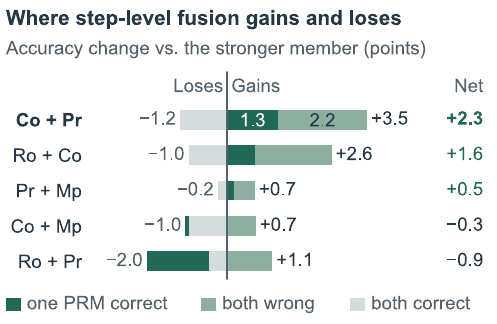}
\caption{Change in accuracy of step-level Residual fusion against each
pair's stronger member (RQ3), split by whether one, neither or both of
the two PRMs select correctly; points of all $1{,}273$ questions,
four-seed means.}
\label{fig:rq3}
\end{figure}

\begin{table}[tb]\centering\small
\setlength{\tabcolsep}{0pt}
\begin{tabular*}{\columnwidth}{@{\extracolsep{\fill}}lccccc@{}}
\toprule
System & Policy & Verifier & Retr. & $N$ & MedQA \\
\midrule
MedS3           & self-evol.\ & MCTS val.\   & --     & 32 & .730 \\
Med-PRM         & frozen      & full FT      & 32     & 64 & .731 \\
\textbf{Ours (fused)} & frozen & \textbf{LoRA} & 5 & 32 & .730 \\
\bottomrule
\end{tabular*}
\caption{8B medical PRM systems on the five-option MedQA test set:
best-of-$N$ selection by each verifier as reported in its paper (MedS3
$0.7297$; Med-PRM $0.7306$ with an unmodified Llama-3.1-8B-Instruct
policy); ours is a four-seed mean (sd $0.005$). Retr.: retrieved passages per
question.}
\label{tab:external}
\end{table}

\textbf{Fusion turns complementarity into accuracy, and does so with
fewer resources.} For Correctness and \prog{}, step-level Residual
fusion reaches $0.730$ (Table~\ref{tab:trained2x2}a): $2.3$ points
above \prog{}, the stronger of the two ($95\%$ CI $[0.8, 3.9]$), $3.1$
points above majority vote, and above the best of the nine PRMs
($0.712$). This configuration was selected by cross-validation on
training questions. Of the $2.3$ points, $1.4$ need no training:
averaging the two PRMs' standardized step scores already gives $0.721$. Residual is also the
best of the three operators: it has the highest accuracy in four of
the five pairs, and cross-validation selects it in all five. Which
level is better depends on the pair: under all three operators,
step-level fusion is higher for Correctness with \prog{} and for
Rollout with Correctness, and trajectory-level fusion for Rollout with
\prog{}. Among comparable systems, $0.730$ matches the accuracy that
two other 8B-scale systems report on the same test set
(Table~\ref{tab:external}: MedS3 $0.730$ \citep{meds32025}, Med-PRM
$0.731$ \citep{medprm2025}), while using clearly fewer resources.
Med-PRM uses $64$ candidates and $32$ retrieved passages per question,
trains on $11{,}678$ questions and fully fine-tunes its verifier; we
use $32$ candidates and $5$ passages per question, train on $5{,}000$
questions, and train under $1\%$ of the parameters of a full fine-tune
for each PRM. MedS3 fine-tunes its policy through two rounds of
self-evolution; our policy is left untouched.

\textbf{The gain has two sources, and the larger one is questions that
both PRMs get wrong.} Sorting the questions by whether one, neither or
both of the two PRMs select correctly shows where fusion gains and
where it loses (Fig.~\ref{fig:rq3}). On questions where only one PRM is
correct, the outcome depends on the pair: the best, Correctness with \prog{}, gains
$1.3$ points over always following the stronger member, while the
worst, Rollout with \prog{}, loses $1.6$. On questions where both PRMs
are wrong, all five pairs recover some ($0.5$ to $2.2$ points): fusion
ranks first a correct candidate that neither PRM had ranked first,
which only re-ranking all candidates can do. On questions where both
PRMs are correct, fusion loses a small part ($0.2$ to $1.2$ points). In
all five pairs, what is recovered on the second kind of question
exceeds what is gained on the first; summing the three, three pairs
have a positive net gain, and the $2.3$ points of Correctness with
\prog{} are $1.3$ plus $2.2$ minus $1.2$. This also explains why large
headroom does not mean a large gain: headroom is only the most that can
be gained on the first kind of question, and Rollout with Correctness,
which has the largest headroom ($8.0$ points), gains only $0.7$ points
there.

\textbf{The gains remain without training a fuser and without fixing
the pair in advance.} The five pairs above were fixed in advance and
their fusers were trained. Table~\ref{tab:trained2x2}b removes both
conditions: Correctness, \prog{}, MedPRM and Likelihood form six pairs,
and each pair is fused in two training-free ways, by averaging the two
PRMs' standardized scores or by averaging the ranks they give the
candidates. So that a pair can be chosen on training questions, these
four PRMs are trained on questions disjoint from those used for the
choice. The twelve options differ widely, from $0.4$ points below the
stronger member to $3.3$ points above it, so a choice is needed, and
training questions suffice to make it: they select the
standardized-score average of Correctness and MedPRM, which is
significantly above both members on the test set. The simpler rank
average does better still for Correctness with MedPRM and Correctness
with \prog{}: it is about $3$ points above the stronger member, and
remains significant after correction for multiple comparisons. One to
two points of these gains again come from questions that both PRMs get
wrong, so the pattern of the previous paragraph is not specific to
learned fusion.

\textbf{A third PRM adds further gains, and most of the gain needs no
trained fuser.} Averaging the standardized scores of Correctness,
\prog{} and MedPRM gives $0.727$, above every two-PRM combination in
Table~\ref{tab:trained2x2}b; under each of the three fusion methods,
the three PRMs are at least as accurate as any two of them. Learned
Residual fusion of the three reaches $0.715$, $2.5$ points above the
strongest member (adjusted $95\%$ CI $[0.5, 4.5]$). This gain comes
from the added PRM, not from a larger fusion network: with networks of
the same size, reading MedPRM alone gives $0.683$, reading the two PRMs
selected for learned fusion (Correctness and \prog{}) gives $0.695$,
and only reading all three gives $0.715$, which is $3.3$ points
($[1.6, 4.9]$) and $2.0$ points ($[0.7, 3.4]$) higher. Comparing the
two kinds of fusion, for Correctness, \prog{} and MedPRM the
standardized-score average is at least as accurate as learned fusion in
every combination, and the three-PRM average is the highest entry of
Table~\ref{tab:trained2x2}b. On MedQA, then, most of the fusion gain comes from
putting the PRMs' judgments together and is available without training
a fuser.

\subsection{Fusion across Tasks and Domains}
\label{sec:results-ood}
\begin{table}[tb]\centering\small
\setlength{\tabcolsep}{0pt}
\begin{tabular*}{\columnwidth}{@{\extracolsep{\fill}}lccc@{}}
\toprule
 & PubMedQA & MMLU & MATH-500 \\
\midrule
Stronger PRM       & .590 & .796 & .804 \\
Weaker PRM         & .574 & .780 & .786 \\
Majority vote      & .586 & .808 & .778 \\
Rank average       & .586 & .799 & .812 \\
\midrule
Fuser from MedQA   & .601 & .806 & -- \\
\quad + target scale   & .599 & .810 & -- \\
\quad + target weights & .672 & .803 & -- \\
Fuser fit on target & .670 & .804 & .817 \\
\midrule
Gain over stronger & $+8.0$ & $+0.8$ & $+1.3$ \\
Adjusted 95\% CI   & $[4.5, 11.8]$ & $[-0.8, 2.4]$ & $[-0.8, 3.5]$ \\
\bottomrule
\end{tabular*}
\caption{Fusion beyond MedQA. PubMedQA and MMLU (six medical subjects)
reuse Correctness and \prog{} trained on MedQA; fusers are fit on $500$
and $132$ target training questions and tested on $500$ and $1{,}089$
questions, PubMedQA with its abstracts as
evidence. MATH-500 fuses two public PRMs with a Residual fuser over hidden representations, fit on
$500$ training questions. Gains (points) compare the target-fit fuser with the
stronger PRM.}
\label{tab:ood}
\end{table}

\textbf{Effective across tasks.} Correctness and \prog{}, trained on MedQA, are
applied unchanged to two other medical tasks (Table~\ref{tab:ood}).
PubMedQA differs from MedQA in form, asking for yes, no or maybe on the
basis of an abstract. Carrying over the fuser trained on MedQA gives
$0.601$, about the same as the stronger member ($0.590$); refitting the
fuser on the $500$ PubMedQA training questions gives $0.670$, $8.0$
points above the stronger member (adjusted $95\%$ CI $[4.5, 11.8]$).
Table~\ref{tab:ood} separates the two parts of this adaptation:
replacing the score standardization with the target task's changes
nothing, while refitting the fuser's weights alone yields the whole
gain. The gain is not due to an extra trainable network: a network of
the same size that reads a single PRM and is trained on the target task
is about as accurate as that PRM, and plainly averaging the two PRMs
brings no gain here either. The medical subjects of MMLU are
multiple-choice questions like MedQA, and there the fuser trained on
MedQA works directly: it is already above both members ($0.806$ against
$0.796$ and $0.780$), and refitting leaves it essentially unchanged
($0.804$). The same pair of PRMs thus remains worth fusing on other
tasks; when the task differs much from MedQA, the fuser needs refitting
on a small number of target questions.

\textbf{Effective across domains.} On MATH-500, the candidates come
from a different policy and the two PRMs are publicly released
mathematics PRMs that we did not train; we only train the fuser, on
$500$ MATH training questions. Residual fusion over the two PRMs' hidden
representations reaches $0.817$, above both PRMs ($0.804$ and $0.786$)
in all four seeds; the rank average, which needs no training, reaches
$0.812$, while majority vote reaches only $0.778$. Of the nine fusion
variants we ran, eight are above both PRMs.

\section{Discussion and Limitations}
\label{sec:discussion}
Fusing two PRMs answers more questions correctly in two ways. On
questions where only one PRM is correct, fusion picks the correct one.
On questions where both are wrong, fusion finds a correct answer among
the other candidates. Both occur in our experiments, and the second is
often the larger. We draw three recommendations.

\textbf{Choosing a partner.} A partner for a PRM should be correct
where that PRM is wrong. A PRM trained with a different kind of
supervision does this better than a second copy of the same design.

\textbf{Fusing.} Fusion should use the scores or ranks that each PRM
gives to all candidates, so that both kinds of question can be won;
choosing only among the candidates the PRMs select wins only the first
kind. First, average the PRMs'
scores or ranks: this needs no training and already yields most of the
gain on MedQA. Second, when training questions are available, train a
fuser: use the Residual operator, which is the most stable across our
five pairs, and try both levels, since the better one differs between
pairs. When the new task differs much from the original one, plain
averaging may not help, and training the fuser becomes important.
Third, add further PRMs: in our experiments, fusing three PRMs is at
least as accurate as fusing any two of them.

\textbf{Choosing among options.} Headroom alone should not decide the
pair, since the pair with the largest headroom is not the one that
gains the most. Which pair and which fusion method to use can be
settled by comparing them on training questions.

\textbf{Scope.} The nine-PRM comparison and the per-question analysis
use one 8B policy and one candidate pool on MedQA; PubMedQA, MMLU and
MATH-500 each test the fusion of one pair of PRMs. 
Extending these analyses to more policies, tasks such as MedMCQA
\citep{pal2022medmcqa}, and PRM designs is future work.

\section{Conclusion}
We compared nine differently designed PRMs on one frozen policy and
shared candidate pools. They select with similar accuracy but are
correct on different questions: every pair is complementary, and two
PRMs of different designs fuse better than two of the same design.
Fusion turns this complementarity into accuracy: on MedQA, fusing the
Correctness and \prog{} PRMs reaches $0.730$, $2.3$ points above the
stronger of the two and matching the accuracy of two published systems
that use more resources. Gains are obtained even without training a
fuser, and a third PRM raises them further; on other tasks and domains,
fusion is again above every PRM it combines. Besides training a
stronger single PRM, fusing differently designed PRMs is therefore
another effective way to improve reasoning accuracy.

\section*{Acknowledgments}
Xungang Gu, Ming Liu and Hua Wang were supported by the Australian
Research Council (ARC) Linkage Project (LP220200746). He Zhang and
Ruohua Xu were funded by the project of Construction of ``LUFFA AI''
Publishing Industry Model Knowledge Service Platform (Phase II) (Project
No.~2026Z01).

\bibliography{aaai_prm_fusion}

\clearpage
\appendix
\setcounter{table}{0}
\setcounter{figure}{0}
\setcounter{equation}{0}
\renewcommand{\thetable}{S\arabic{table}}
\renewcommand{\thefigure}{S\arabic{figure}}
\renewcommand{\theequation}{S\arabic{equation}}
\twocolumn[{\centering\LARGE\bfseries Technical Appendix\par\medskip}]
\noindent This appendix gives the details behind the main text.
Appendix~\ref{app:prms} describes how each PRM is built and labeled
(Sec.~\ref{sec:design}); Appendix~\ref{app:fusion} the candidate pools
and fusion training (Secs.~\ref{sec:fusion} and~\ref{sec:protocol});
Appendix~\ref{app:agg} the aggregator comparison of RQ1;
Appendix~\ref{app:pairs} all $36$ PRM pairs and the two design
comparisons of RQ2; and Appendix~\ref{app:transfer} the fuser seeds and
the transfer settings of Sec.~\ref{sec:results-ood}.

\section{PRM Construction and Teacher Labels}
\label{app:prms}

Table~\ref{tab:nine} places the nine PRMs in the design space of
Sec.~\ref{sec:design}. One teacher, DeepSeek-v4-flash, labels the
steps for Correctness, Progress and Generative.

\paragraph{Confidence.} Confidence reads the frozen policy's token
distributions along a completed trajectory and scores the trajectory
by its negative mean token entropy.

\paragraph{Likelihood.} Likelihood measures how a prefix changes the
policy's answer margin~\citep{mcnig2026}: the log score of the correct
option minus the largest log score among the incorrect options. The
increase of this margin over the question-only margin, passed through
a sigmoid, is the training target. At test time the PRM predicts it
from the prefix, without the gold answer.

\paragraph{Implicit.} Implicit trains a policy adapter on the binary
outcomes of $40{,}000$ trajectories and scores a step by the sum of
the token log-probability ratios between the adapted and the frozen
policy~\citep{yuan2025implicit}.

\paragraph{Rollout and Tree.} Rollout labels a prefix by the fraction
of eight independent continuations that reach the gold answer; the
last step of a trajectory takes the trajectory's own outcome. Tree
shares continuations across prefixes through a search tree ($672$
trees with $24$ simulations each, $16{,}040$ labeled nodes) and backs
up the outcomes to the visited nodes. Both PRMs learn to predict these
labels, so scoring the shared candidates needs no new continuations.

\paragraph{Correctness.} The teacher sees the question, the options,
the gold answer, the retrieved passages and the reasoning up to the
current step, and rates the step's local factual or medical
correctness; it may also use established medical knowledge. A factually
sound step can score high even if it does little to advance the
solution. The prompt gives five anchors: correct ($0.90$--$1.00$),
mostly correct ($0.70$--$0.89$), neutral or unverifiable
($0.40$--$0.60$), flawed ($0.20$--$0.39$) and wrong ($0.00$--$0.19$).
The PRM learns the rating from the question, the passages and the
prefix, without the gold answer.

\paragraph{\prog{}.} The teacher sees the question, the options and the
entire numbered solution, without the gold answer or passages, and
labels each step by its effect on reaching the correct answer:
\emph{PROG} for a useful inference that advances the solution,
\emph{NEUT} for setup, restatement or a step with no clear effect, and
\emph{REG} for a wrong turn that makes a correct answer substantially
less likely. The training targets are $1$, $0.5$ and $0$. The teacher
can thus use later steps to label an earlier one, while the PRM sees
only the prefix. When the teacher labeled $300$ sampled trajectories
a second time, the two runs agreed on $84.5\%$ of $1{,}828$ aligned
steps (Cohen's $\kappa=0.710$).

\paragraph{Generative.} The teacher sees the question, the options and
the entire numbered solution, without the gold answer or passages, and
writes for each step a short critique and a \emph{Yes}/\emph{No}
verdict: \emph{No} for a decisive, answer-changing mistake, \emph{Yes}
for a sound inference, setup, restatement or minor imprecision. The PRM
is trained on the critique and verdict tokens of $16{,}000$ labeled
steps. At test time it generates a critique from the prefix and scores
the step by the probability of \emph{Yes}, renormalized over \emph{Yes}
and \emph{No}.

\paragraph{MedPRM.} MedPRM trains on the step labels released by
Med-PRM~\citep{medprm2025}, which a judge assigned after seeing the
whole solution, the retrieved evidence and the gold answer. At test
time it receives the question, the evidence and the prefix.

\paragraph{Shared training setup.} Likelihood, Rollout, Tree,
Correctness, \prog{} and MedPRM each train on $16{,}000$ labeled steps.
They use LoRA adapters (rank $16$, $\alpha=32$, dropout $0.05$) on the
four attention projections and the three feed-forward projections, and
a two-layer head that maps the final non-padding token's
$4{,}096$-dimensional representation through $256$ hidden units and a
ReLU to a scalar, followed by a sigmoid. Training uses AdamW with
learning rate $2\times10^{-4}$, weight decay $0.01$ and linear decay
after a $5\%$ warmup, a batch size of four with eight
gradient-accumulation steps, and one pass over the data; training and
scoring share one input template, with at most $1{,}280$ tokens. The
\prog{} PRMs of the teacher comparison are trained with two seeds and
three passes each.

\section{Candidate Pools and Fusion Training}
\label{app:fusion}

\paragraph{Candidate pools.} The frozen Llama-3.1-8B-Instruct policy
samples $32$ solutions per MedQA test question with vLLM at temperature
$0.7$ and at most $1{,}024$ new tokens. The prompt asks for numbered
reasoning steps; the parser splits the reasoning at the step numbers
and treats unnumbered reasoning as a single step. A selection is
correct when its extracted answer letter matches the gold option. PRMs
that read evidence receive the first five of the $32$ passages that
Med-PRM~\citep{medprm2025} retrieved for each question.

\paragraph{Fuser.} Scores are standardized with each PRM's mean and
standard deviation on the fusion-training questions. Step-level fusion
reads aligned steps; trajectory-level fusion reads each PRM's
aggregated score and, for networks that read representations, its
hidden representation averaged over steps. Fixed weight learns one
mixing coefficient. Gating and Residual apply layer normalization to
the concatenated PRM representations, followed by a $96$-unit hidden
layer, a ReLU, dropout $0.3$ and a scalar output; the output is clipped
to $[-5,5]$ and used as the residual, or passed through a sigmoid to
give the gate. The output layer starts at zero, so both networks start
from the average of the two scores. A step-level fuser aggregates its
fused step scores $z_t$ by the soft minimum $\sum_t w_t z_t$ with
$w_t=\exp(-z_t/0.3)/\sum_j\exp(-z_j/0.3)$.

\paragraph{Loss.} For a training question with both correct and wrong
candidates, let $s_+$ and $s_-$ be the smooth maxima,
$0.5\log\sum_i\exp(z_i/0.5)$, of the fused scores of the correct and of
the wrong candidates. The loss is $\log(1+\exp(s_- - s_+))$. Training
uses Adam with learning rate $0.2$ for Fixed weight and $0.003$ for the
networks.

\paragraph{Training questions and selection.} The PRMs train on
candidates of $5{,}000$ MedQA training questions. For the five pairs of
Table~\ref{tab:trained2x2}(a), $1{,}500$ of these questions were sampled
for fusion; after removing every trajectory that had contributed a
training example to any PRM, $1{,}117$ questions with $12$ candidates
each remained. For each pair, five-fold cross-validation over these
questions compares the six learned configurations, and the chosen fuser
is refit on all of them for the median of the best epoch counts across
folds. Table~\ref{tab:trained2x2}(b) instead sets aside $750$ questions
that no PRM trained on and uses them to choose among six pairs and two
score forms. Both experiments are tested on the same $1{,}273$ MedQA
test questions.

\section{Step Aggregators}
\label{app:agg}

Table~\ref{app:tab:agg} rescores each PRM's stored step scores with four
common aggregators. On $254$ of the $1{,}273$ questions all $32$
candidates are correct and on $69$ all are wrong, so the aggregator can
change the outcome only on the remaining $950$. The effect depends on
the PRM (Sec.~\ref{sec:results-rq1}); the largest spread for one PRM is
$2.4$ points, for \prog{} between the geometric mean and the last step.

\begin{table}[htbp]
\centering
\small
\setlength{\tabcolsep}{4.5pt}
\begin{tabular}{@{}lccccc@{}}
\toprule
PRM & Fixed & Min & Mean & Geom.\ mean & Last \\
\midrule
Likelihood  & .677 & .663 & .663 & .665 & .650 \\
Implicit    & .661 & .661 & .652 & ---  & .656 \\
Rollout     & .675 & .675 & .678 & .676 & .664 \\
Tree        & .650 & .650 & .664 & .661 & .669 \\
Correctness & .690 & .695 & .690 & .694 & .692 \\
\prog{}     & .707 & .707 & .715 & .716 & .692 \\
Generative  & .697 & .697 & .698 & .697 & .712 \\
MedPRM      & .712 & .712 & .711 & .720 & .701 \\
\bottomrule
\end{tabular}
\caption{MedQA selection accuracy under four step aggregators. Fixed:
each PRM's aggregator in Table~\ref{tab:nine} (product for Likelihood,
mean without the last step for Correctness, minimum for the others).
Implicit scores can be negative, so their geometric mean is undefined.
Confidence scores whole trajectories and is not listed.}
\label{app:tab:agg}
\end{table}

\section{All PRM Pairs and Design Comparisons}
\label{app:pairs}

Table~\ref{app:tab:pairs} lists every pair behind
Fig.~\ref{fig:rq2}(a) and the headroom of Sec.~\ref{sec:results-rq2}.
Accuracies use each PRM's fixed aggregator.
Table~\ref{tab:trained2x2}(a) instead uses the members' scores as
supplied to the fusers, so a few of its values differ slightly; for
Correctness with MedPRM, for example, the headroom is $6.0$ points
there and $6.3$ here.

The rank correlation of two PRMs is Spearman's $\rho$ between their
scores of the candidates of one question, averaged over the questions
with at least three candidates and non-constant scores from both;
tied scores receive their average rank. When a PRM gives several
candidates the same top score, it selects the first of them.
Across $1{,}000$ resamples of the $1{,}273$ questions, both ends of every
pair's $95\%$ bootstrap interval lie within $0.02$ of the observed
correlation.

To read the table, take Correctness and \prog{}: \prog{} selects
correctly on $29.1\%$ of the questions Correctness gets wrong, and
Correctness on $24.9\%$ of those \prog{} gets wrong. Choosing the right
one of the two on every question would reach $0.780$, $7.3$ points
above \prog{} ($0.707$).

\begin{table*}[t]\centering\footnotesize\setlength{\tabcolsep}{5pt}
\begin{tabular}{@{}lrrrrrrrr@{}}
\toprule
& & \multicolumn{2}{c}{Accuracy}
& \multicolumn{1}{c}{Both}
& \multicolumn{2}{c}{Partner correct given an error}
& \multicolumn{1}{c}{Either}
& \multicolumn{1}{c}{Headroom} \\
Pair $(A,B)$ & $\rho$ & $A$ & $B$ & wrong & $B$ given $A$ wrong & $A$ given $B$ wrong & correct & (points) \\
\midrule
Cf+Co & .21 & .668 & .690 & .236 & .287 & .238 & .764 & 7.4 \\
Cf+Mp & .14 & .668 & .712 & .214 & .353 & .254 & .786 & 7.3 \\
Cf+Ge & .09 & .668 & .697 & .229 & .310 & .246 & .771 & 7.5 \\
Cf+Im & $-.01$ & .668 & .661 & .226 & .318 & .333 & .774 & 10.5 \\
Cf+Lk & .02 & .668 & .677 & .226 & .318 & .299 & .774 & 9.7 \\
Cf+Pr & .16 & .668 & .707 & .219 & .339 & .252 & .781 & 7.4 \\
Cf+Ro & .14 & .668 & .675 & .228 & .313 & .300 & .772 & 9.7 \\
Cf+Tr & .06 & .668 & .650 & .242 & .270 & .309 & .758 & 9.0 \\
Co+Mp & .40 & .690 & .712 & .225 & .276 & .219 & .775 & 6.3 \\
Co+Ge & .30 & .690 & .697 & .229 & .261 & .244 & .771 & 7.4 \\
Co+Im & .08 & .690 & .661 & .224 & .278 & .340 & .776 & 8.6 \\
Co+Lk & .33 & .690 & .677 & .235 & .243 & .273 & .765 & 7.5 \\
Co+Pr & .35 & .690 & .707 & .220 & .291 & .249 & .780 & 7.3 \\
Co+Ro & .32 & .690 & .675 & .230 & .258 & .292 & .770 & 8.0 \\
Co+Tr & .12 & .690 & .650 & .241 & .223 & .312 & .759 & 6.9 \\
Mp+Ge & .36 & .712 & .697 & .218 & .243 & .282 & .782 & 7.0 \\
Mp+Im & .21 & .712 & .661 & .224 & .221 & .340 & .776 & 6.4 \\
Mp+Lk & .31 & .712 & .677 & .220 & .235 & .319 & .780 & 6.8 \\
Mp+Pr & .39 & .712 & .707 & .219 & .238 & .252 & .781 & 6.8 \\
Mp+Ro & .42 & .712 & .675 & .229 & .205 & .297 & .771 & 5.9 \\
Mp+Tr & .14 & .712 & .650 & .228 & .208 & .350 & .772 & 6.0 \\
Ge+Im & .15 & .697 & .661 & .225 & .256 & .336 & .775 & 7.8 \\
Ge+Lk & .25 & .697 & .677 & .228 & .249 & .294 & .772 & 7.5 \\
Ge+Pr & .30 & .697 & .707 & .225 & .259 & .233 & .775 & 6.8 \\
Ge+Ro & .27 & .697 & .675 & .237 & .218 & .271 & .763 & 6.6 \\
Ge+Tr & .08 & .697 & .650 & .240 & .207 & .314 & .760 & 6.3 \\
Im+Lk & .22 & .661 & .677 & .248 & .269 & .231 & .752 & 7.5 \\
Im+Pr & .17 & .661 & .707 & .226 & .333 & .228 & .774 & 6.7 \\
Im+Ro & .23 & .661 & .675 & .252 & .257 & .225 & .748 & 7.3 \\
Im+Tr & .07 & .661 & .650 & .249 & .266 & .289 & .751 & 9.0 \\
Lk+Pr & .31 & .677 & .707 & .223 & .309 & .239 & .777 & 7.0 \\
Lk+Ro & .37 & .677 & .675 & .247 & .236 & .242 & .753 & 7.6 \\
Lk+Tr & .19 & .677 & .650 & .247 & .236 & .296 & .753 & 7.6 \\
Pr+Ro & .43 & .707 & .675 & .236 & .196 & .275 & .764 & 5.7 \\
Pr+Tr & .26 & .707 & .650 & .234 & .201 & .332 & .766 & 5.9 \\
Ro+Tr & .25 & .675 & .650 & .251 & .227 & .283 & .749 & 7.4 \\
\bottomrule
\end{tabular}
\caption{All $36$ PRM pairs on MedQA (codes as in Table~\ref{tab:nine}).
Both wrong and either correct are fractions of all questions; each
partner-correct column uses only the questions the other PRM gets
wrong. Headroom is either correct minus the stronger member's accuracy,
in points.}
\label{app:tab:pairs}
\end{table*}

\paragraph{Step-level audit.} For the audit in
Sec.~\ref{sec:results-rq2}, we sampled $100$ trajectories with aligned
Correctness and \prog{} labels. An author reread every step whose
Correctness label was at least $0.9$ and whose \prog{} label was
regression. In $25$ trajectories at least one such step was factually
sound but led the solution away from the answer.

\paragraph{Same design or different designs.} Fig.~\ref{fig:rq2}(b,
left) uses two independently trained instances each of Correctness and
\prog{}. They form two same-design pairs and four cross-design pairs,
all fused with the same architecture and four fuser seeds. For each
test question we average the $16$ cross-design and the $8$ same-design
outcomes before taking their difference; the interval in
Sec.~\ref{sec:results-rq2} is a paired bootstrap over the $1{,}273$
questions with $10{,}000$ draws.

\paragraph{What the teacher sees.} For Fig.~\ref{fig:rq2}(b, right),
the teacher labeled the same steps twice with the gold answer withheld:
once seeing the solution up to the current step, and once seeing the
whole solution. Within each of two seeds, the two \prog{} PRMs had
identical inputs, initialization, training order and optimizer
settings. With prefix labels, their mean rank correlation was $0.310$
with Correctness and $0.346$ with MedPRM; with full-solution labels,
$0.291$ and $0.358$. The interval in Sec.~\ref{sec:results-rq2}
averages the two seeds within each question and resamples questions
$20{,}000$ times, with a Bonferroni correction for two comparisons. Here
a correlation that is undefined on a question counts as zero, whereas
Fig.~\ref{fig:rq2}(a) averages only over the questions where it is
defined.

\section{Fuser Seeds and Transfer Settings}
\label{app:transfer}

\paragraph{Fuser seeds.} Learned fusion is reported as the mean of four
fuser seeds, with the PRMs fixed. Fixed weight gives the same accuracy
in all four seeds for every pair at both levels. For Correctness and
\prog{}, step-level Residual reaches $0.731$, $0.723$, $0.734$ and
$0.733$ (mean $0.730$, SD $0.005$). Table~\ref{app:tab:seeds} gives the
four seeds of the target-fit fusers of Table~\ref{tab:ood}; every seed
is above the stronger PRM on all three tasks.

\paragraph{Transfer settings.} For PubMedQA, the $500$ expert-labeled
questions outside the official $500$-question test set are the target
training questions, and each question's abstract is its evidence. For
MMLU, the six medical subjects are anatomy ($135$ test questions),
clinical knowledge ($265$), college biology ($144$), college medicine
($173$), medical genetics ($100$) and professional medicine ($272$),
$1{,}089$ in total; after removing overlapping and duplicate stems,
$132$ development and validation questions remain for fitting. Both
medical fusers choose their epoch by five-fold cross-validation on the
training questions. For MATH-500, the fuser reads the two PRMs' aligned
step representations and standardized step logits; it is fit on $500$
MATH training problems, chooses its epoch on another $200$, and the
$500$ test problems are held out.

\begin{table}[h]
\centering\small
\begin{tabular*}{\columnwidth}{@{\extracolsep{\fill}}lrrrr@{}}
\toprule
 & \multicolumn{4}{c}{Fuser seed}\\
\cmidrule(lr){2-5}
Test set & 0 & 1 & 2 & 3\\
\midrule
PubMedQA & 67.80 & 68.60 & 67.00 & 64.60\\
MMLU (six subjects) & 80.62 & 80.17 & 80.62 & 80.26\\
MATH-500 & 82.40 & 81.60 & 81.80 & 81.00\\
\bottomrule
\end{tabular*}
\caption{Test accuracy (\%) of each fuser seed in the target-fit row of
Table~\ref{tab:ood}. Within a task, the PRMs and test candidates are
fixed.}
\label{app:tab:seeds}
\end{table}

\end{document}